\input{appendix_on}

\documentclass[letterpaper]{article}
\usepackage{aaai2027}
\usepackage[hyphens]{url}
\usepackage{graphicx}
\usepackage{natbib}
\usepackage{caption}
\usepackage{amsmath}
\usepackage{amssymb}
\usepackage{booktabs}
\newcommand{\sysname}{\textsc{HarnessKG}}
\newcommand{\gptoss}{gpt-oss-120b}

\newcommand{\sdAcc}{88.7}
\newcommand{\uspAcc}{24.0}
\newcommand{\lawAcc}{55.0}
\newcommand{\multiSeeds}{42, 43, 44}
\newcommand{\sdAccMulti}{87.4 $\pm$ 1.4}
\newcommand{\uspAccMulti}{21.3 $\pm$ 2.5}
\newcommand{\lawAccMulti}{53.3 $\pm$ 3.8}
\newcommand{\multiTriadAvg}{54.0 $\pm$ 1.7}
\newcommand{\multiTriadAvgBare}{54.0}
\newcommand{\floorSdMulti}{66.5 $\pm$ 0.9}
\newcommand{\floorUspMulti}{12.0 $\pm$ 1.7}
\newcommand{\floorLawMulti}{9.3 $\pm$ 2.1}
\newcommand{\floorTriadMulti}{29.3 $\pm$ 0.5}
\newcommand{\multiTriadAvgTOne}{53.8 $\pm$ 1.6}
\newcommand{\mceSdMulti}{81.0 $\pm$ 2.7}
\newcommand{\mceUspMulti}{23.7 $\pm$ 2.1}
\newcommand{\mceLawMulti}{49.7 $\pm$ 1.5}
\newcommand{\mceMultiTriadAvg}{51.4 $\pm$ 0.6}
\newcommand{\mhLocalSd}{88.2}
\newcommand{\mhLocalUsp}{18.0}
\newcommand{\mhLocalLaw}{49.0}
\newcommand{\mhLocalAvg}{51.7}
\newcommand{\aceSdMulti}{76.4 $\pm$ 0.9}
\newcommand{\aceUspMulti}{12.0 $\pm$ 4.6}
\newcommand{\aceLawMulti}{39.3 $\pm$ 2.1}
\newcommand{\aceMultiTriadAvg}{42.6 $\pm$ 1.5}
\newcommand{\dSdMce}{+6.4}
\newcommand{\dSdMceCI}{+3.1, +10.1}
\newcommand{\dUspMce}{-2.3}
\newcommand{\dUspMceCI}{-6.0, +1.0}
\newcommand{\dLawMce}{+3.7}
\newcommand{\dLawMceCI}{-0.7, +8.3}
\newcommand{\dSdAce}{+11.0}
\newcommand{\dSdAceCI}{+7.1, +15.1}
\newcommand{\dUspAce}{+9.3}
\newcommand{\dUspAceCI}{+4.3, +14.7}
\newcommand{\dLawAce}{+14.0}
\newcommand{\dLawAceCI}{+6.7, +21.7}
\newcommand{\dTriadMce}{+2.6}
\newcommand{\dTriadMceCI}{+0.4, +4.9}
\newcommand{\dTriadAce}{+11.4}
\newcommand{\dTriadAceCI}{+8.1, +14.8}
\newcommand{\sdFloor}{65.1}
\newcommand{\sdFew}{78.8}
\newcommand{\sdBm}{85.8}
\newcommand{\sdDense}{87.3}
\newcommand{\uspFloor}{8.0}
\newcommand{\uspFew}{13.0}
\newcommand{\uspBm}{18.0}
\newcommand{\uspDense}{14.0}
\newcommand{\lawFloor}{6.0}
\newcommand{\lawFew}{29.0}
\newcommand{\lawBm}{33.0}
\newcommand{\lawDense}{22.0}
\newcommand{\sdGraph}{71.7}
\newcommand{\uspGraph}{12.0}
\newcommand{\lawGraph}{17.0}
\newcommand{\graphTriadAvg}{33.6}
\newcommand{\graphTriadCtx}{2.80k}
\newcommand{\sdLight}{77.4}
\newcommand{\uspLight}{9.0}
\newcommand{\lawLight}{15.0}
\newcommand{\lightTriadAvg}{33.8}
\newcommand{\lightTriadCtx}{3.08k}
\newcommand{\sdHippo}{84.0}
\newcommand{\uspHippo}{15.0}
\newcommand{\lawHippo}{23.0}
\newcommand{\hippoTriadAvg}{40.7}
\newcommand{\hippoTriadCtx}{2.35k}
\newcommand{\sdSage}{86.3}
\newcommand{\uspSage}{17.0}
\newcommand{\lawSage}{24.0}
\newcommand{\sageTriadAvg}{42.4}
\newcommand{\sageTriadCtx}{2.49k}
\newcommand{\sdHgr}{69.3}
\newcommand{\uspHgr}{12.0}
\newcommand{\lawHgr}{15.0}
\newcommand{\hgrTriadAvg}{32.1}
\newcommand{\hgrTriadCtx}{3.22k}
\newcommand{\usgPoolDelta}{2.2}
\newcommand{\usgPoolCiLo}{0.0}
\newcommand{\usgPoolCiHi}{4.4}
\newcommand{\tmSdDelta}{+3.8}
\newcommand{\tmSdP}{.115}
\newcommand{\tmUspDelta}{+6.0}
\newcommand{\tmLawDelta}{+12.0}
\newcommand{\tmPoolDelta}{+6.3}
\newcommand{\tmPoolP}{6.9\!\times\!10^{-5}}
\newcommand{\tmPoolWl}{34/8}

\newcommand{\lawCoverageSeedCount}{three}
\newcommand{\lawSeenAcc}{72.6}
\newcommand{\lawComboAcc}{48.5}
\newcommand{\lawUnseenAcc}{30.3}
\newcommand{\lawStrictUnseenN}{84}
\newcommand{\lawStrictUnseenCorrect}{20}
\newcommand{\lawUnseenRecallNum}{30}
\newcommand{\lawUnseenRecallDen}{93}
\newcommand{\lawUnseenRecallPct}{32.3\%}
\newcommand{\lawUnseenRecallNoMem}{0/31}
\newcommand{\lawStrictUnseenNoMem}{0/28}
\newcommand{\floorTriadAvg}{26.4}
\newcommand{\floorTriadCtx}{0.04k}
\newcommand{\fewTriadAvg}{40.3}
\newcommand{\fewTriadCtx}{12.5k}
\newcommand{\bmTriadAvg}{45.6}
\newcommand{\bmTriadCtx}{2.65k}
\newcommand{\denseTriadAvg}{41.1}
\newcommand{\denseTriadCtx}{2.46k}
\newcommand{\mhTriadAvg}{48.6}
\newcommand{\mhTriadCtx}{11.4k}
\newcommand{\evoTriadAvg}{55.9}
\newcommand{\evoTriadCtx}{4.30k}
\newcommand{\onAvg}{52.1}
\newcommand{\onCtx}{3.6k}
\newcommand{\statSd}{84.9}
\newcommand{\statUsp}{19.0}
\newcommand{\statLaw}{52.0}
\newcommand{\statTriadAvg}{52.0}
\newcommand{\statTriadCtx}{4.34k}
\newcommand{\statTriadDelta}{3.9}
\newcommand{\statPoolFix}{29}
\newcommand{\statPoolBreak}{13}
\newcommand{\statPoolP}{.020}
\newcommand{\statPoolN}{412}
\newcommand{\bonN}{9}
\newcommand{\bonTriadAvg}{53.0}
\newcommand{\bonTriadCtx}{4.29k}
\newcommand{\bonSdP}{.052}
\newcommand{\bonUspP}{.375}
\newcommand{\bonLawP}{1.0}
\newcommand{\bonPoolWl}{27/13}
\newcommand{\bonPoolDelta}{+3.4}
\newcommand{\bonPoolP}{.038}
\newcommand{\dsModel}{DeepSeek-V4-Flash}

\newcommand{\dsMsNoMemSd}{71.2}
\newcommand{\dsMsHkgSdPm}{86.5 $\pm$ 2.6}
\newcommand{\dsMsDeltaSd}{15.3}
\newcommand{\dsMsWlSd}{131/34}
\newcommand{\dsMsNoMemUsp}{12.0}
\newcommand{\dsMsHkgUspPm}{26.0 $\pm$ 4.4}
\newcommand{\dsMsDeltaUsp}{14.0}
\newcommand{\dsMsWlUsp}{51/9}
\newcommand{\dsMsNoMemLaw}{13.0}
\newcommand{\dsMsHkgLawPm}{64.7 $\pm$ 1.5}
\newcommand{\dsMsDeltaLaw}{51.7}
\newcommand{\dsMsWlLaw}{156/1}
\newcommand{\dsMsNoMemLawF}{.239}
\newcommand{\dsMsHkgLawFPm}{.728 $\pm$ .015}
\newcommand{\dsMsNoMemAvg}{32.1}
\newcommand{\dsMsHkgAvgPm}{59.0 $\pm$ 1.2}
\newcommand{\dsMsDeltaAvg}{27.0}
\newcommand{\dsMsPoolWl}{338/44}
\newcommand{\dsMsN}{1{,}236}
\newcommand{\dsMsPMax}{.049}
\newcommand{\renderPerLabel}{2}
\newcommand{\renderCover}{14}
\newcommand{\renderDensityTau}{0.5}
\newcommand{\searchSeedBuilds}{2}
\newcommand{\searchMutations}{3}
\newcommand{\searchMinibatch}{10}
\newcommand{\searchFoldSize}{25}
\newcommand{\searchScreenMargin}{1}
\newcommand{\searchRungMargin}{0}
\newcommand{\searchCrossoverP}{0.6}
\newcommand{\searchShrinkNZero}{8}
\newcommand{\searchDirectives}{four}
\newcommand{\densitySd}{2.32}
\newcommand{\densityUsp}{0.98}
\newcommand{\densityLaw}{0.60}
\newcommand{\abMemSdD}{20.3}
\newcommand{\abMemUspD}{13.0}
\newcommand{\abMemLawD}{46.0}
\newcommand{\abMemPoolD}{24.8}
\newcommand{\abMemPoolWl}{109/7}
\newcommand{\abMemPoolP}{1.2\!\times\!10^{-24}}
\newcommand{\cfFlatSd}{2.1}
\newcommand{\cfFlatUsp}{1.0}
\newcommand{\cfFlatLaw}{3.5}
\newcommand{\cfFlatWl}{45/27}
\newcommand{\cfFlatP}{.044}
\newcommand{\cfFlatLawWl}{13/6}
\newcommand{\cfBinSd}{0.2}
\newcommand{\cfBinUsp}{3.0}
\newcommand{\cfBinLaw}{5.5}
\newcommand{\cfBinPool}{1.9}
\newcommand{\cfBinWl}{52/36}
\newcommand{\cfBinP}{.109}
\newcommand{\cfBonSd}{4.7}
\newcommand{\cfBonUsp}{3.0}
\newcommand{\cfBonLaw}{1.0}

\title{HarnessKG: Evolving Hypergraph Memory for LLM Context Engineering}
\author{
    Jo\~ao Viterbo Vieira\textsuperscript{\rm 1},
    Jos\'e P. Carvalho\textsuperscript{\rm 1,2},
    A. Pedro Aguiar\textsuperscript{\rm 1,2}
}
\affiliations{
    \textsuperscript{\rm 1}Faculty of Engineering, University of Porto, Portugal\\
    \textsuperscript{\rm 2}SYSTEC-ARISE, University of Porto, Portugal\\
    joaoviterbovieira@gmail.com, jpcarvalho@fe.up.pt, apra@fe.up.pt
}

\begin{document}
\maketitle

\begin{abstract}
Large language models (LLMs) have demonstrated remarkable capabilities,
but continue to exhibit structural limitations. They do not inherently
learn continuously or maintain persistent memory, and their reasoning can
be limited and difficult to audit. The performance of LLM-based systems
depends both on model weights and on their harness, the set of mechanisms
that determines what information is stored, retrieved, and presented to
the model. Context engineering seeks to optimize these inputs at inference
time, but harness design still depends heavily on manual decisions.

We introduce \sysname{}, a method that improves an LLM's performance by
evolving its external memory, structured as a knowledge hypergraph. The
system uses an evolutionary loop in which memory candidates are modified,
evaluated by the model itself on validation data, and selected only when
there is empirical evidence that the change improves performance. In this
way, the structure and content of memory themselves become objects of
search and optimization.

Across medical, chemical, and legal benchmarks, \sysname{} improves
accuracy over prompting the frozen model without memory. It achieves the
highest observed accuracy on each benchmark among the retrieval methods
evaluated and the highest average accuracy among the harness optimization
methods evaluated under a shared protocol. The selected knowledge
hypergraphs also improve a second frozen model's average accuracy when
transferred unchanged. These findings show that task knowledge acquired
through experience can be inspected and reused across models.
\end{abstract}

\section{Introduction}
\label{sec:intro}

A Large Language Model (LLM) system depends on more than its parametric
weights: at inference time, instructions, demonstrations, retrieved
evidence, and external memory also shape its behavior, adapting it
substantially without parameter updates
\citep{brown2020,rag2020,mallen2023}. We call the mechanisms that create
this inference environment the \emph{harness}: they decide what to retain,
how to organize and retrieve it, and how to render it as context; even
with a fixed model, harness design changes accuracy, context cost, and
generalization \citep{metaharness2026}.

Most harnesses are designed by hand, but recent systems automate this.
Agentic Context Engineering (ACE) evolves textual playbooks from execution experience
\citep{ace2025}; GEPA combines natural-language reflection with Pareto-based
prompt evolution \citep{gepa2025}; Meta-Context Engineering (MCE) co-evolves context-engineering skills
and artifacts \citep{mce2026}; and Meta-Harness searches harness source code
directly \citep{metaharness2026}. Together they establish inference-time
context and control logic as optimization targets, but they share a
constraint: every candidate costs model calls, so search budgets are small
and overfitting to limited development data is a risk.

\begin{figure}[t]
\centering
\includegraphics[width=\columnwidth]{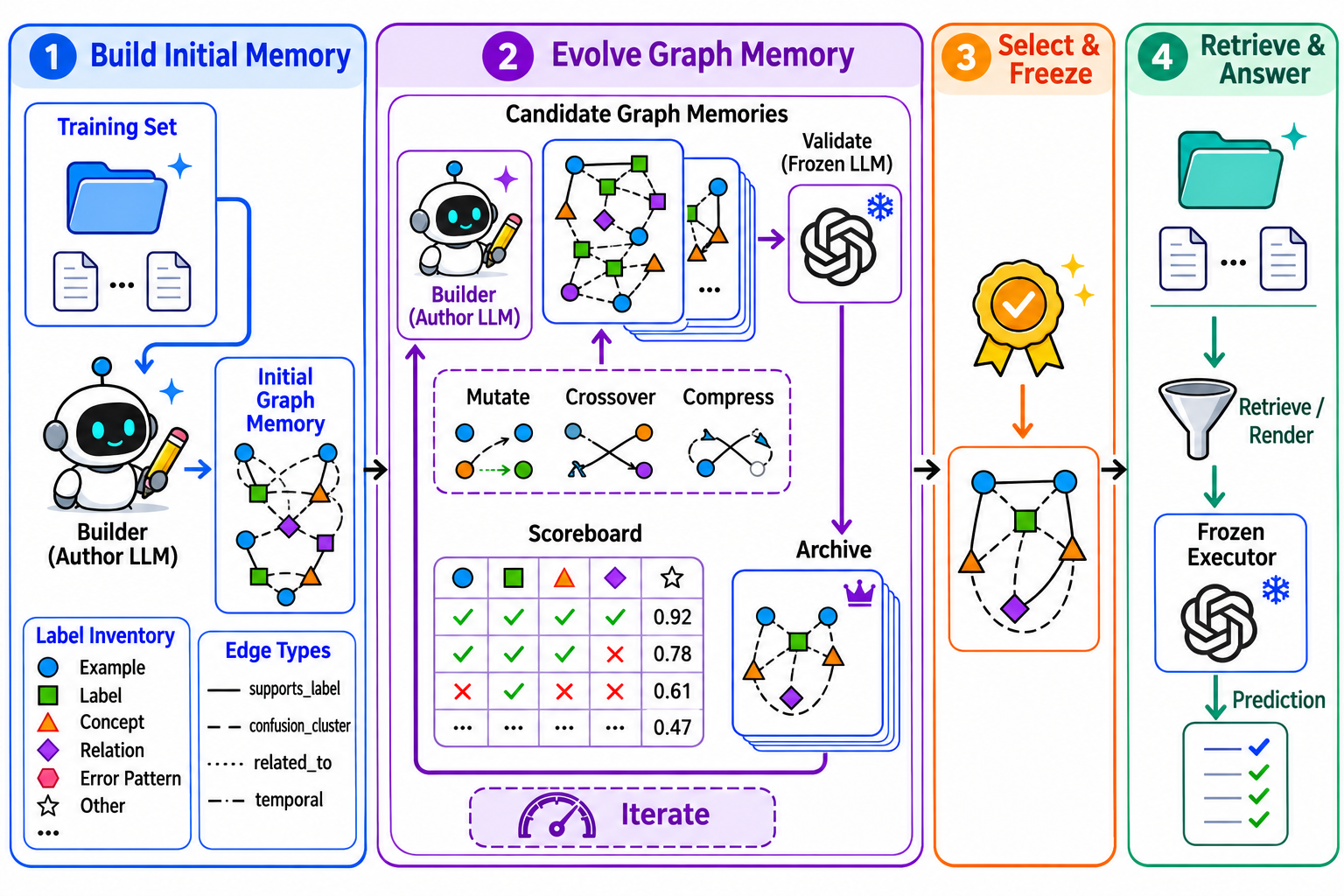}
\caption{\textbf{The \sysname{} pipeline.} An LLM builder authors a typed
specification from training data, and a deterministic compiler turns it
into a hypergraph. Validation scores from the frozen executor drive the
evolutionary search. The selected graph is frozen before test and serves
one retrieve--render--answer call per query.}
\label{fig:graph}
\end{figure}

These methods, however, optimize prompts, playbooks, files, or
procedures; we study a different optimization target, the external memory itself.
Passage retrieval largely treats evidence as independent segments.
Graph-based retrieval instead makes entities and relations explicit
\citep{graphrag2024,lightrag2024,hipporag2024}, while hypergraphs keep
n-ary relations intact as single hyperedges and preserve structured evidence for retrieval
\citep{hypergraphrag2025,holmes2024}. Existing graph and
hypergraph-based retrieval-augmented generation (RAG) systems, however, treat construction as a fixed
preprocessing step and optimize retrieval or generation over the result,
not the memory graph itself against downstream predictive performance. We hypothesize that directly
 optimizing structured external memory improves task performance, particularly when discriminative information
 depends on explicit cross-label distinctions that retrieval alone struggles to recover.
Unlike GraphRAG and HyperGraphRAG, which optimize retrieval over a fixed graph, HarnessKG treats the memory graph itself as the optimization target and searches for graph content that maximizes downstream validation accuracy under fixed context and evaluation budgets.

We introduce \sysname{}, which evolves an external knowledge
hypergraph for a frozen language model. Candidate graphs encode label
semantics, discriminative cues, cross-label relationships,
disambiguation rules, representative instances, and corrections derived
from execution errors. The frozen executor's predictions score each
candidate, and its evaluation traces guide later revisions, so the builder
gains experience across the search: it revises specifications from past
failures and recombines those that succeeded. The graph
remains external to the executor, so it can be inspected, modified, and
reused independently. At inference, \sysname{} retrieves a query-relevant subgraph
and renders it deterministically as budget-capped context for one answer
call: the goal is a compact memory that improves the executor within a
fixed context budget, not maximal graph size or retrieval volume.

We evaluate \sysname{} using a frozen executor on medical (S2D), chemical (USPTO), and legal benchmarks (LawBench): disease prediction, retrosynthesis, and criminal-charge prediction. No-memory prompting, fixed demonstrations \citep{brown2020}, BM25 \citep{bm25_2009}, and dense retrieval \citep{sbert2019} share the executor, splits, context budget, and evaluator. Held-out test sets are never used for construction, search, or selection. We find that:

\begin{itemize}
\item \textbf{Structured memory, not more context.} \sysname{} lifts the
frozen executor from 29.3 to \multiTriadAvgBare{}\%
average accuracy over no-memory prompting (24.7 pp), with
the paired per-task gain significant on all three tasks
(\S\ref{sec:analysis-memory}).
\item \textbf{Best average among re-run harness optimizers.} On one shared
protocol and serving lane, \sysname{} achieves the best average against
ACE, MCE, and Meta-Harness, a margin of \dTriadAce{}~pp over ACE (\S\ref{sec:results}).
\item \textbf{Transfers unmodified to a second executor.} Served to
\dsModel{} \citep{deepseekv4_2026} with no rebuilding or reselection, the frozen artifacts gain
$+\dsMsDeltaAvg$~pp on average and improve every task on every seed
(\S\ref{sec:analysis-portability}).
\item \textbf{Score-guided memory search helps when similarity retrieval is
insufficient.} \sysname{} matches dense retrieval on S2D but wins
substantially on LawBench (\lawAcc{} vs.\ \lawDense{}), where
class-discriminative structure matters; ported graph- and hypergraph-RAG
baselines do not outperform BM25 on average (\S\ref{sec:results-regimes}).
\end{itemize}

We make the following three contributions: (i) hypergraph external memory formulated
as a search object optimized by a frozen model's downstream accuracy;
(ii) a procedure for finding effective graph configurations under a
small, fixed evaluation budget; and (iii) an evaluation of evolved
structured memory against no-memory, few-shot, conventional-retrieval,
and leading context- and harness-engineering baselines (ACE, MCE,
Meta-Harness) across three regimes.
\section{Related Work}
\label{sec:related}

\paragraph{Inference-time adaptation and harness optimization.}
Language models acquire parametric knowledge during training and
non-parametric knowledge from inference context \citep{mallen2023},
including instructions and demonstrations \citep{brown2020}, retrieved
evidence \citep{rag2020}, and stored instances accessed through
nearest-neighbor or learned-exemplar methods
\citep{knnlm2020,kate2022,epr2022}. Unlike fine-tuning, distillation, and
weak-to-strong training \citep{hinton2015,burns2023}, these approaches
leave the model fixed, making their artifacts inspectable and reusable
across models. Early work searched over prompts, declarative
language-model programs, and agent architectures
\citep{opro2024,dspy2023,textgrad2025,adas2024}. More recently,
LLM-guided evolution has discovered improved algorithms and
self-improving agents \citep{alphaevolve2025,dgm2025}, while Meta-Harness
searches harness source code directly with the model fixed
\citep{metaharness2026}. These methods optimize prompts, programs,
policies, or procedures. In contrast, \sysname{} targets a complementary
object: the structured external memory supplied to a fixed executor and
inference procedure.

\paragraph{Evolving contexts and memory.}
Recent work adapts inference context through output refinement, experience accumulation, and persistent memory.
 Reflexion and Self-Refine revise outputs from natural-language feedback;
ExpeL and STaR distil experience into reusable insights or rationales
\citep{reflexion2023,selfrefine2023,expel2024,star2022}; Dynamic Cheatsheet
and Voyager accumulate knowledge and skills at inference
\citep{dynamiccheatsheet2025,voyager2023}; MemGPT pages external memory in
and out of context \citep{memgpt2023}.
ACE evolves itemized playbooks through generation, reflection, and curation
\citep{ace2025}; GEPA evolves prompts from execution traces with
Pareto-based selection \citep{gepa2025}; MCE co-evolves context-engineering
skills and their artifacts \citep{mce2026}. All treat persistent context as
a search object, but represent it as text.
Separately, agent memory has moved toward dynamically linked, revised
graphs \citep{amem2025,arigraph2024}, and SAGE improves graph memory
through reader--writer feedback \citep{sage2026}: adaptation by
interaction or retrieval signals.
\sysname{} instead makes alternative task-memory configurations an explicit
search population, selected by the held-out predictive accuracy of a frozen
classifier.

\paragraph{Graph and hypergraph memory.}
Graph-based RAG makes entities and relations explicit. GraphRAG builds an
entity graph with community summaries \citep{graphrag2024}; LightRAG
combines local and global relational retrieval \citep{lightrag2024};
HippoRAG retrieves associative evidence with Personalized PageRank, with
HippoRAG\,2 extending it to continual memory
\citep{hipporag2024,hipporag2_2025}; Zep and MRAgent target temporally
evolving agent memory \citep{zep2025,mragent2026}. Yet binary-relation
graph RAG can underperform flat retrieval when the query needs no
multi-hop composition \citep{hypergraphrag2025,whentograph2026}: structure
must justify its cost in each regime.
Prior work on n-ary knowledge formats studies the representation
intrinsically, learning embeddings that predict missing links
\citep{hinge2020,stare2020,hgnn2019}, whereas \sysname{} uses
qualifier-bearing relations extrinsically, rendered as symbolic
context and scored through a downstream executor.
Prior work thus explores hypergraph representation
\citep{hypergraphrag2025} and adaptive graph memory \citep{sage2026}
separately; to our knowledge, none optimizes the hypergraph memory
artifact itself with frozen-executor performance as the search objective.
\S\ref{sec:analysis-structure} tests what the graph structure adds.
\section{\sysname{}: Evolving Hypergraph Memory}
\label{sec:method}

\sysname{} optimizes external, non-parametric memory for a frozen
language-model executor in three stages (Fig.~\ref{fig:graph}). An LLM
builder writes a typed specification from the training split, a
deterministic compiler converts it into a hypergraph, and an evolutionary
search scores the resulting candidates on validation data through the
frozen executor. The selected artifact is frozen before test and used in
one retrieve--render--answer call. Scoring functions, caps, constants, and
the full search procedure are in the appendix.

\subsection{Problem Setting and Objective}
\label{sec:method-setting}

Given training, validation, and test splits $D_{\mathrm{tr}},V,D_{\mathrm{te}}$ over inputs $\mathcal X$
and labels $\mathcal Y$, the executor is a frozen model
$f:\mathcal T\rightarrow\mathcal Y$ over textual prompts $\mathcal T$,
fixed throughout construction, selection, and inference. A
memory artifact is a triple $M=(G,\rho,\ell)$: a memory graph $G=(N,E)$
with typed nodes $N$
and qualifier-bearing relations $E$, a
retrieval operator $\rho$ returning a query-relevant subgraph $\rho(x,G)$,
and a renderer $\ell$ serializing that subgraph to text; $\mathcal M$
denotes the space of such candidate artifacts. For query $x$ the rendered
context is $c_x(G)=\ell(\rho(x,G))$, and the predicted label $\hat y$ is obtained
with one executor call
\begin{equation}
\hat y=f\bigl(c_x(G)\oplus x\bigr),
\label{eq:prediction}
\end{equation}
with $\oplus$ denoting deterministic concatenation. Two budgets constrain
the problem: a per-query \emph{context budget} $L\in\mathbb{N}_{>0}$ on
rendered memory, and a \emph{search budget} $B\in\mathbb{N}_{>0}$ in
executor item-evaluations (one call on one validation item for one
candidate).

Let $m(\hat y,y)$ be the item-level metric,
defined as $\mathbf{1}\{\hat y=y\}$ for
single-label classification and as the
task-specific instance-level score otherwise.
The validation score is
$J(M)=|V|^{-1}\sum_{(x_i,y_i)\in V}
m(\hat y_i,y_i)$,
where $\hat y_i$ is given by
Eq.~\eqref{eq:prediction}. A \emph{search plan}
$\pi=\bigl(T,\{M_t\}_{t\le T},\{V_t\}_{t\le T}\bigr)$ evaluates $T$
candidates $M_t=(G_t,\rho,\ell)\in\mathcal M$ on validation subsets $V_t\subseteq V$ and
returns one of them, $\hat M_\pi$. \sysname{} solves the budgeted problem
\begin{equation}
\begin{aligned}
\max_{\pi}\ \ & J(\hat M_\pi)
\quad\text{s.t.}\quad |c_x(G_t)|\le L \quad \forall x,\ t\le T, \\
& \textstyle\sum_{t=1}^{T}|V_t|\le B,
\qquad V_t\subseteq V.
\end{aligned}
\label{eq:objective}
\end{equation}
The last constraint confines all search feedback to validation. Because
$\rho$ and $\ell$ are fixed deterministic procedures parameterized by $G$,
the search changes graph content, not model parameters. The search
space is therefore the graph plus a bounded retrieval-policy block
(\S\ref{sec:method-usage}).

\paragraph{Leakage control.}
The search uses validation feedback both to revise
memory artifacts and to select candidates.
To separate these roles, validation is partitioned
once into an \emph{authoring fold} $F_0$ and a
disjoint \emph{selection fold} $V_{\mathrm{sel}}$.
Mutation and crossover receive failure traces and
label-level credit from $F_0$ only, while
$V_{\mathrm{sel}}$ provides numerical scores that
are never verbalized back to the builder.
The search controller may still use these scores
for archive membership, parent and complementary-pair
choice, screening, promotion, and final selection.
Thus, the separation restricts builder-facing
feedback, not adaptive selection.
Test-set discipline is stated with the protocol
in \S\ref{sec:setup}.

\subsection{Authoring and Compilation}
\label{sec:method-build}

The builder does not write graph structure directly. Given the label
inventory, the full training split ($D_{\mathrm{tr}}$) as
$\langle$index, text, label$\rangle$ records, and one of
\searchDirectives{} diversity directives, it returns a typed
\emph{specification} $\sigma$: per-label blocks of discriminative cues,
training exemplar indices, \texttt{distinguish} rules naming a confusable
label and the deciding difference, and optional task-wide rules.

\begin{figure}[t]
\centering
\includegraphics[width=\columnwidth]{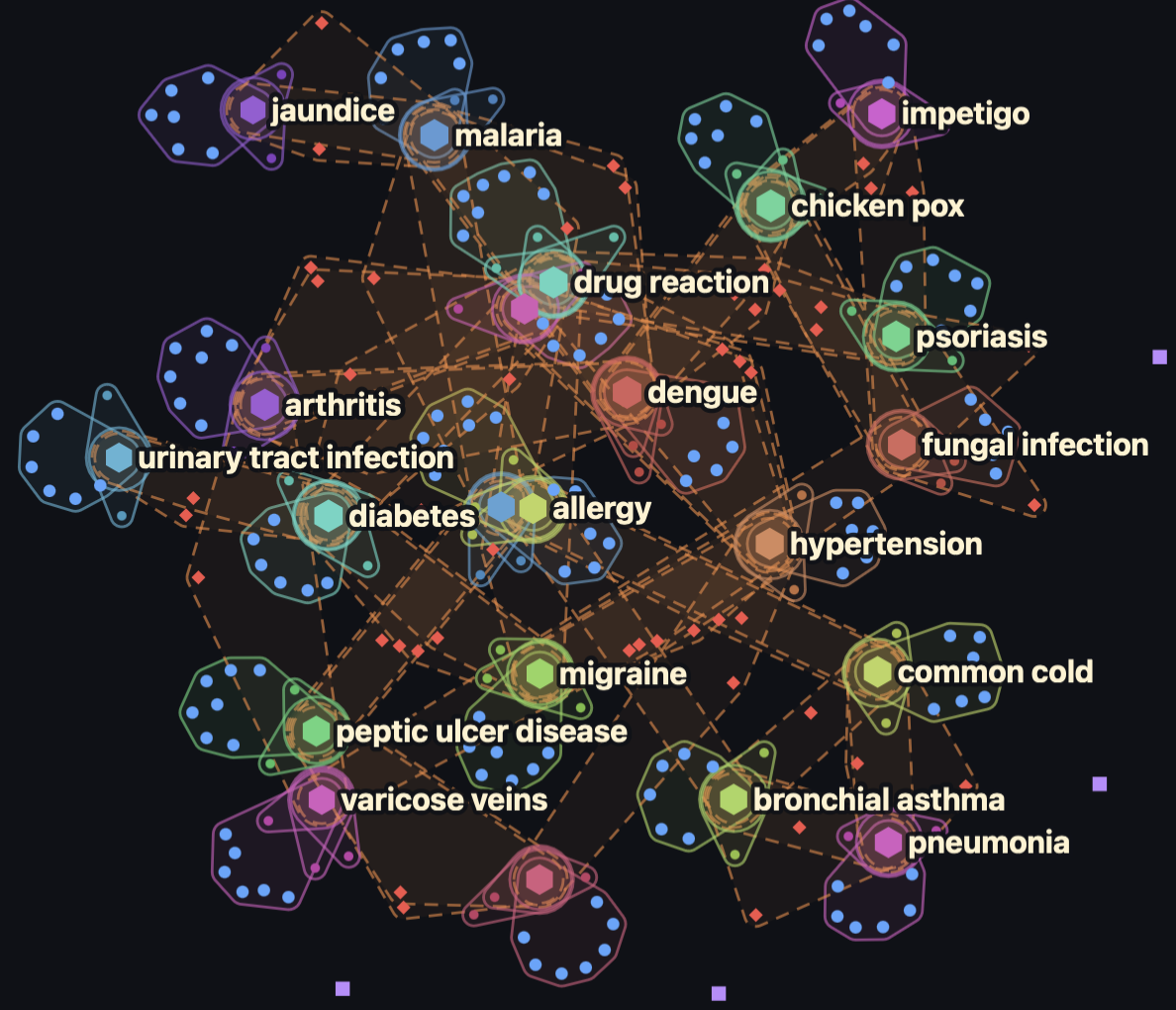}
\caption{\textbf{A compiled hypergraph memory} (Symptom2Disease).
Each region is one hyperedge. Solid: a label (hexagon) with its
discriminative cues (blue) or one exemplar. Dashed: two confusable labels
and the rule (red diamond) that separates them. Squares: task-wide rules.}
\label{fig:explorer}
\end{figure}

A deterministic compiler maps $\sigma$ to $G=\Gamma(\sigma,D_{\mathrm{tr}})$.
Cue blocks and confusion rules become typed \texttt{supports\_label}
and \texttt{confusion\_cluster} relations in Fig.~\ref{fig:graph} (Fig.~\ref{fig:explorer}
shows a compiled graph); exemplars
attach to their true training label, not a builder-proposed one. A
normalizer caps cues, rules, and block sizes and, on closed-label tasks,
canonicalizes labels against the inventory, so hallucinated labels cannot
enter the graph. Because $\Gamma$ is deterministic, $\sigma$ is the
reproducible, hashable genome used for caching and recombination.
\S\ref{sec:analysis-structure} tests whether the compiled structure
matters beyond content by re-rendering the same information without graph
traversal.

\subsection{Retrieval and Rendering}
\label{sec:method-usage}

The retrieval--rendering pair $(\rho,\ell)$ in Eq.~\eqref{eq:prediction}
is deterministic, model-free, and fixed across tasks; retrieval combines
exemplar similarity with graph-guided expansion over confusable labels.
For a query, $\rho$ strips the literal prefix and suffix shared by all
training items, then ranks exemplar nodes by inverse document frequency
(IDF)-weighted lexical overlap on word tokens and character trigrams; the
searchable \texttt{policy} block can instead specify BM25, dense, or fused
sparse--dense scoring. Retrieval keeps at most
\renderPerLabel{} exemplars per label, drawn only from the
\renderCover{} labels with the highest-ranked best exemplar, preserving
label diversity when near-duplicates of one label dominate the ranking.

Retrieval additionally traverses the graph when it contains at least
\renderDensityTau{} \texttt{confusion\_cluster} edges per label, a quality
gate against expanding structure-poor memories; all reported artifacts
pass it (\densitySd{}, \densityUsp{}, and \densityLaw{} on S2D, USPTO,
and LawBench). Starting from top-ranked exemplars and
query-matching cues, traversal collects same-label demonstration
hyperedges, follows leading labels to their confusable siblings, and
returns one boundary exemplar and one distinguishing rule per sibling.
Remaining budget is filled from the similarity ranking, so traversal only
adds evidence; without an applicable sibling, $\rho$ reduces to the
similarity-only \emph{flat} counterfactual in
\S\ref{sec:analysis-structure}.

The renderer $\ell$ serializes the retrieved subgraph in a fixed order
under budget $L$: cue and \texttt{distinguish} blocks for retrieved
labels, global rules, selected exemplars, and finally boundary cases. It
admits blocks greedily, drops whole blocks rather than truncating them,
and orders exemplars by ascending similarity so the nearest demonstration
sits adjacent to the query.

\subsection{Evolutionary Search}
\label{sec:method-search}

The search maintains evaluated candidates, an item-level scoreboard
$s[c,i]$, and an archive of complementary error profiles. It alternates
between generating candidate specifications, evaluating them under a
fixed budget, and promoting only candidates that keep outperforming their
reference parent. It is seeded by \searchSeedBuilds{} diverse
\textsc{Build} calls on $D_{\mathrm{tr}}$, each evaluated on all of $V$.

\paragraph{Archive and parents.}
A fully evaluated candidate enters the archive if it alone answers some
validation item correctly, preserving complementary behavior rather than
only the best mean. Parent sampling favors candidates covering more of
this instance frontier \citep{gepa2025,mapelites2015}; with the
failure-driven revisions below, the builder thus retains and recombines
what succeeded and rewrites what did not.

\paragraph{Mutation and recombination.}
Model-authored edits are \emph{whole-specification rewrites}, not diffs or
graph commands, so recompilation keeps every candidate well formed. For
parent $p$, the builder receives its specification and an $F_0$ failure
pack (each error's input, gold and predicted labels, gold-label presence
in retrieved context, and ranked confusion pairs) and returns at most
\searchMutations{} strategy-diverse revisions within the same size
envelope, forcing
replacement or sharpening rather than accumulation. Only
content-hash-novel revisions survive; with no $F_0$ failures, the builder
instead compresses the specification while preserving decisions.
Recombination requires no model call: with probability
$p_x=\searchCrossoverP{}$, the search
performs deterministic label-block crossover between the two archive
members with the least-overlapping win sets, exchanging whole semantic
units.

\paragraph{Budgeted screening.}
Executor calls dominate cost, so candidates are deduplicated by content
hash and evaluated on a successive-halving ladder that spends the full
budget only on early evidence of improvement \citep{jamieson2016}.
Validation is partitioned once per seed into folds of
$\kappa=\min(\searchFoldSize{},\lfloor|V|/2\rfloor)$ items, the first
being the authoring fold $F_0$ of \S\ref{sec:method-setting}; every
candidate consumes the folds in the same order, so candidates at equal
depth are scored on identical items. Each candidate is gated only against
its \emph{reference}, the incumbent it must beat (the parent of a
mutation, the stronger member of a crossover, the incumbent for a restart
build), by its paired wins minus losses $\Delta$ on the items both have
been scored on. It is first screened on a failure-biased,
\searchMinibatch{}-item minibatch and admitted iff
$\Delta\ge\searchScreenMargin{}$; it then climbs one fold at a time, from
$F_0$, while $\Delta\ge\searchRungMargin{}$, and otherwise spending on it
stops permanently. A candidate that clears every fold has been scored on
all of $V$ (\emph{promotion}).

\paragraph{Selection.}
Only candidates scored on all of $V$ are eligible, a set never empty
because the seed builds are. A candidate halted on the ladder is
discarded, never compared on a truncated mean, so an optimistic partial
score cannot win. We rank the eligible candidates by a shrunk mean over
the items outside the authoring fold,
\begin{equation}
\hat{\mu}_c=\frac{\sum_{i\in O_c} s[c,i]+n_0\bar{\mu}}
{|O_c|+n_0},
\label{eq:selection}
\end{equation}
where $O_c$ is the set of items outside $F_0$ on which $c$ was scored
($V_{\mathrm{sel}}$ for every eligible candidate), $\bar\mu$ is the
population mean, and $n_0=\searchShrinkNZero{}$ is a pseudo-count fixed
across tasks and seeds \citep{bkl1999,dwork2015}; ties favor less rendered
context. Excluding $F_0$ is consequential: ranking by the mean over all of
$V$ would have selected a different artifact in six of our nine completed
searches. Shrinkage, by contrast, cannot reorder eligible candidates, which
share $O_c$ and $\bar\mu$; it only calibrates the reported validation
estimate and ranks partially scored candidates when leftover budget
completes the most promising one.
\section{Experimental Setup}
\label{sec:setup}

\paragraph{Tasks and metrics.}
We reuse the tasks and the fixed train/validation/test split files
distributed with Meta-Harness, which originate from MCE.
\textbf{Symptom2Disease} (S2D; 200/50/212) maps English symptom narratives to
one of 22 diagnoses, scored by accuracy \citep{symptom2disease2023}.
\textbf{USPTO-50k} (50/30/100) is single-step retrosynthesis, scored by
canonicalized exact set match on the reactant SMILES \citep{uspto50k2016}.
\textbf{LawBench} (200/50/100) maps Chinese case facts to a subset of the
202-charge CAIL2018 catalog; search optimizes per-item atomic F1, and we
report exact-set accuracy and micro-F1 \citep{lawbench2023}.

\paragraph{Models.}
Every system, including the re-run ACE, MCE, and Meta-Harness baselines,
uses the same frozen \gptoss{} executor \citep{gptoss2025} on one serving
lane, with one answer call per item at temperature~0. This is the setting
used for construction and validation, so every artifact is tested exactly
as selected. The builder is Claude Sonnet 5 \citep{claudesonnet5_2026},
invoked as an agentic CLI subprocess; it reads training files and the
$F_0$ failure pack (\S\ref{sec:method-setting}), never test items.
For LawBench charges absent from the training subset it may add conservative
definitions from pretrained knowledge (\S\ref{sec:analysis-coverage}).
Re-run baselines keep their official optimizers: ACE uses the executor model
for all roles; MCE and Meta-Harness use Claude Opus 4.8
\citep{claudeopus48_2026} agents.

\paragraph{Budgets and baselines.}
Each task receives $B=9|V|$ executor item-evaluations (450/270/450),
shared between minibatch screens and full validation passes. \sysname{} and Meta-Harness each make 9 authoring calls per task;
ACE and MCE run their official configurations. \sysname{}'s rendered
memory is capped at $L=9{,}000$ characters, and injected executor tokens
are reported as Ctx. The measured baseline panel shares our executor,
splits, evaluator, and single-call protocol: no memory, fixed
demonstrations (unbounded, diagnostic only), BM25, dense retrieval
\citep{bm25_2009,sbert2019}, and the structured retrievers of
\S\ref{sec:related}.

\paragraph{Protocol.}
Search sees training and validation data only. Test data is touched only
after an artifact is frozen: each system receives one primary held-out
evaluation, and later diagnostics reuse the frozen artifacts without
rebuilding or reselection. Results are means over three authoring seeds (\multiSeeds) unless a
seed is given. Search orchestration is deterministic given
cached model outputs (fixed hash seed; specifications, artifacts, and
scores cached by content hash). All retrieval, rendering, and search
constants are harness-level defaults, identical across tasks, seeds, and
candidates; none was tuned per dataset or on test data, and the searchable
retrieval policy (\S\ref{sec:method-usage}) is left at its default in
every reported run. Exact model identifiers, decoding settings, and the
value, function, and provenance of every constant are in the appendix.
\section{Results}
\label{sec:results}

We follow the Meta-Harness text-classification evaluation
\citep{metaharness2026}, itself built on ACE and MCE
\citep{ace2025,mce2026}, under the protocol of \S\ref{sec:setup}.
Construction cost and the full online panel are in the appendix.

\begin{table*}[t]
\centering
\footnotesize
\setlength{\tabcolsep}{6.5pt}
\renewcommand{\arraystretch}{1.0}
\begin{tabular}{@{}l c c c|c@{}}
\toprule
& \multicolumn{3}{c}{Datasets}
& \multicolumn{1}{c}{Avg.} \\
\cmidrule(lr){2-4}
\cmidrule(l){5-5}
Harness
& S2D
& USPTO
& LawBench
& Acc. \\
\midrule
ACE
& \aceSdMulti
& \aceUspMulti
& \aceLawMulti
& \aceMultiTriadAvg \\
MCE
& \mceSdMulti
& \mceUspMulti
& \mceLawMulti
& \mceMultiTriadAvg \\
Meta-Harness$^{\ddagger}$
& \mhLocalSd
& \mhLocalUsp
& \mhLocalLaw
& \mhLocalAvg \\
\textbf{\sysname{} (ours)}
& \sdAccMulti
& \uspAccMulti
& \lawAccMulti
& \multiTriadAvg \\
\midrule
\multicolumn{5}{@{}l}{\textit{Paired difference (pp), \sysname{} $-$ baseline,
on the shared items; item-clustered 95\% CI}} \\
\addlinespace[2pt]
\quad vs.\ MCE
& \dSdMce~[\dSdMceCI]
& \dUspMce~[\dUspMceCI]
& \dLawMce~[\dLawMceCI]
& \dTriadMce~[\dTriadMceCI] \\
\quad vs.\ ACE
& \dSdAce~[\dSdAceCI]
& \dUspAce~[\dUspAceCI]
& \dLawAce~[\dLawAceCI]
& \dTriadAce~[\dTriadAceCI] \\
\bottomrule
\end{tabular}
\caption{\textbf{Primary multi-seed offline comparison with re-run
baselines} (test accuracy, \%): mean $\pm$ sample s.d.\ over the three
seeds; $^{\ddagger}$ marks the single-seed Meta-Harness
anchor. All systems score the same held-out items on one serving lane.
The bottom block estimates paired \sysname{}$-$baseline
differences with an item-clustered bootstrap (10{,}000 resamples);
per-seed cells in the appendix. The memory-free floor on
these same items and lane is \floorSdMulti{} / \floorUspMulti{} /
\floorLawMulti{} (triad \floorTriadMulti{})}
\label{tab:offline-multiseed}
\end{table*}

\paragraph{Primary offline comparison.}
All baselines are re-run from their official implementations under the
shared protocol and lane (Table~\ref{tab:offline-multiseed}). \sysname{} improves over ACE on all
three tasks (average \dTriadAce{}~pp, every paired interval excluding
zero) and has the highest three-task average
(\multiTriadAvg{} versus MCE's \mceMultiTriadAvg{}). Against the stronger
MCE the picture is mixed: the S2D gain is clear (\dSdMce{}~pp, item-level
sign test $p<0.001$), whereas USPTO (\dUspMce{}~pp, CI [\dUspMceCI]) and
LawBench (\dLawMce{}~pp, CI [\dLawMceCI]) are statistically
indistinguishable. LawBench per-seed differences ($+7$, $-2$, $+6$~pp) are
volatile, and we do not claim the triad-average margin over MCE
(\dTriadMce{}~pp): its item-clustered and seed-level intervals disagree.
One asymmetry favors the baselines: our memory is authored
by Claude Sonnet~5, while the re-run MCE and Meta-Harness optimizers use
the stronger Claude Opus~4.8 (\S\ref{sec:setup}).

Every seed scores every held-out item, so we emphasize paired comparisons
on shared items, which give tighter intervals than marginal ones. With
three seeds, the $\pm$ values are descriptive, not inferential.

\begin{table}[t]
\centering
\footnotesize
\setlength{\tabcolsep}{2.6pt}
\begin{tabular}{@{}lrrr|rr@{}}
\toprule
& \multicolumn{3}{c|}{Datasets}
& \multicolumn{2}{c}{Avg.} \\
\cmidrule(lr){2-4}
\cmidrule(lr){5-6}
Retriever & S2D & USPTO & Law & Acc & Ctx $\downarrow$ \\
\midrule
No memory
    & \sdFloor & \uspFloor & \lawFloor
    & \floorTriadAvg & \floorTriadCtx \\
Few-shot (all)
    & \sdFew & \uspFew & \lawFew
    & \fewTriadAvg & \fewTriadCtx \\
BM25
    & \sdBm & \uspBm & \lawBm
    & \bmTriadAvg & \bmTriadCtx \\
Dense retrieval
    & \sdDense & \uspDense & \lawDense
    & \denseTriadAvg & \denseTriadCtx \\
GraphRAG
    & \sdGraph & \uspGraph & \lawGraph
    & \graphTriadAvg & \graphTriadCtx \\
LightRAG
    & \sdLight & \uspLight & \lawLight
    & \lightTriadAvg & \lightTriadCtx \\
HippoRAG
    & \sdHippo & \uspHippo & \lawHippo
    & \hippoTriadAvg & \hippoTriadCtx \\
HyperGraphRAG
    & \sdHgr & \uspHgr & \lawHgr
    & \hgrTriadAvg & \hgrTriadCtx \\
SAGE
    & \sdSage & \uspSage & \lawSage
    & \sageTriadAvg & \sageTriadCtx \\
\midrule
\sysname{} (no evolution)
    & \statSd & \statUsp & \statLaw
    & \statTriadAvg & \statTriadCtx \\
\textbf{\sysname{} (offline)}
    & \textbf{\sdAcc} & \textbf{\uspAcc} & \textbf{\lawAcc}
    & \textbf{\evoTriadAvg} & \evoTriadCtx \\
\bottomrule
\end{tabular}

\caption{\textbf{Retrieval and structured-RAG baselines}
(test accuracy, \%; seed~42). \emph{HarnessKG (no evolution)}
is generation~0 of the run whose selected artifact is reported in the
last row; the two rows are item-paired on one serving lane. Ctx denotes mean injected executor tokens.}

\label{tab:rag}
\end{table}

\paragraph{Retrieval and structured-RAG baselines.}
\label{sec:results-regimes}
Each structured retriever in Table~\ref{tab:rag} uses its paper's
recommended configuration. BM25 is
the strongest baseline retriever on average: explicit entities and
relations alone do not beat lexical retrieval here. \sysname{} has the best
point estimate on every task, and its value tracks the task regime. On
near-ceiling S2D, similarity retrieval already finds the discriminative
signal and the graph only matches it. On USPTO, copying neighbors fails
while authored reaction cues succeed. On LawBench, a large closed vocabulary
and fine-grained multi-label distinctions make the answer contract, label
cues, and confusion rules most useful; part of this margin over
corpus-only retrievers reflects charge definitions the builder adds from
pretrained knowledge (\S\ref{sec:setup}). The generation-0 memory already
exceeds BM25 on average (\statTriadAvg{} vs.\ \bmTriadAvg{}), and population
search adds a further \statTriadDelta{} points at nearly identical injected
context (\statTriadCtx{} vs.\ \evoTriadCtx{} tokens). The last two rows
differ only in whether the
population search ran; it is never worse on any task, and pooled over the
\statPoolN{} shared items it fixes \statPoolFix{} predictions and breaks
\statPoolBreak{}
($p=\statPoolP$, exact McNemar). Test accuracy also rises monotonically
with the builder's training-data dose after raw validation saturates, so
more source data improves generalization beyond the first
validation-optimal candidates (appendix).
\S\ref{sec:analysis-structure} isolates the structural part of the gain.

\paragraph{Robustness in the online setting.}
\sysname{} targets offline authoring, but the same substrate supports
streaming: the online variant keeps only the builder, dropping the
population, archive, and validation selection, and revises the graph
every 10 items, applying every revision as emitted. Under
\citet{ace2025}'s prequential protocol (memory begins empty; every
prediction is scored before its label is revealed), online \sysname{}
averages \onAvg\% against Meta-Harness's reported \mhTriadAvg\% on
less than one-third the injected context (\onCtx{} vs.\
\mhTriadCtx{} tokens), winning the two harder tasks. The comparison is descriptive,
not causal: reported harnesses freeze memory after updating on the
labeled training stream, a laxer protocol \citep{metaharness2026}.

\paragraph{Generality: self-authoring.}
\S\ref{sec:analysis-portability} tests dependence on the executor; here
we test dependence on the builder by replacing Sonnet with \gptoss{}, so
builder and executor are the same frozen model. This recovers most of the
benefit, matching S2D near ceiling and trailing on the harder tasks
(appendix).
\section{Ablations and Analysis}
\label{sec:analysis}

Each subsection reuses the frozen artifacts of \S\ref{sec:results}
without rebuilding or reselection. They use the seed-42 artifacts, except
executor transfer and LawBench coverage, which use all three seeds.
Table~\ref{tab:counterfactuals}
collects the paired counterfactuals; contingency tables and selection
calibration are in the appendix.

\begin{table}[t]
\centering
\footnotesize
\setlength{\tabcolsep}{2pt}
\begin{tabular}{@{}lrrrrcr@{}}
\toprule
& \multicolumn{4}{c}{$\Delta$ accuracy (pp)} & & \\
\cmidrule(lr){2-5}
Counterfactual & S2D & USPTO & Law & Pool & $w/l$ & $p$ \\
\midrule
No memory
    & +\abMemSdD & +\abMemUspD & +\abMemLawD & +\abMemPoolD
    & \abMemPoolWl & $\abMemPoolP$ \\
Flat rendering
    & +\cfFlatSd & +\cfFlatUsp & +\cfFlatLaw & +\usgPoolDelta
    & \cfFlatWl & \cfFlatP \\
Binarized
    & $-$\cfBinSd & +\cfBinUsp & +\cfBinLaw & +\cfBinPool
    & \cfBinWl & \cfBinP \\
Text memory
    & \tmSdDelta & \tmUspDelta & \tmLawDelta & \tmPoolDelta
    & \tmPoolWl & $\tmPoolP$ \\
Best-of-$N$
    & +\cfBonSd & +\cfBonUsp & +\cfBonLaw & \bonPoolDelta
    & \bonPoolWl & \bonPoolP \\
\bottomrule
\end{tabular}
\caption{\textbf{Paired counterfactuals} (seed~42): \sysname{} minus each
counterfactual on the same held-out items. $w/l$: pooled discordants
(\sysname{}-only/counterfactual-only correct); $p$: exact McNemar. Flat
and binarized rows pool both decoding temperatures.}
\label{tab:counterfactuals}
\end{table}

\subsection{Removing the Selected Memory}
\label{sec:analysis-memory}

Selected memory drives the gains (Table~\ref{tab:counterfactuals}):
relative to the no-memory ablation, it fixes far more items than it
breaks on every task. All exact McNemar
tests \citep{mcnemar1947} reject equal discordance, with effects large by
Cohen's convention. They are near the ceiling on USPTO and LawBench, where
the ablated arm almost never wins (\abMemPoolWl{} pooled discordants).
Every regression occurs on an item whose correct answer was already
present in context, which indicates executor interference, not missing
evidence. No fixed USPTO item contains the gold reactant SMILES verbatim,
so gains come from authored regularities, not memorized copying. They
also come from how the representation organizes that content
(\S\ref{sec:analysis-structure}--\ref{sec:analysis-textcontrol}).

\subsection{Does the Graph Structure Contribute?}
\label{sec:analysis-structure}

Removing all memory mixes the authored content with the graph
structure that stores it. A content-identical usage counterfactual
separates them: it serializes the same content without graph traversal and
compares the two renderings item by item
(Table~\ref{tab:counterfactuals}).

The structural contribution is confined to LawBench: graph-guided rendering
beats flat serialization by \cfFlatLaw~pp (\cfFlatLawWl{} discordants). On
the two single-label tasks the counterfactual is not distinguishable from
zero, and pooling the three tasks is inconclusive
($+$\usgPoolDelta~pp; the item-clustered 95\% CI
[\usgPoolCiLo, $+$\usgPoolCiHi] touches zero, as shots reuse items).
LawBench alone has set-valued
targets, so it is the only task whose output gives relational grouping
something to preserve.

We also binarized the winning hypergraphs, projecting every hyperedge of
arity above two onto its pairs with identical content and retriever: the
pooled difference favors the hypergraph but is not significant
($+$\cfBinPool~pp, \cfBinWl{} discordants, $p=\cfBinP$).

\subsection{Is the Representation Load-Bearing?}
\label{sec:analysis-textcontrol}

\S\ref{sec:analysis-structure} re-renders a single graph, so it cannot
exclude text as an equally effective container. We therefore re-ran the
entire search with a structured-markdown memory in place of the
compiled hypergraph, holding everything else fixed (builder, splits,
budget, prompt scaffold, context cap, exemplar retrieval, executor lane,
and evaluation items). An audit confirms that the
winning text artifact contains no concept nodes, no
\texttt{confusion\_cluster} relations, and no hyperedges of arity greater
than two.

The graph wins on every task and by \tmPoolDelta~pp pooled
(Table~\ref{tab:counterfactuals}). Per task, the interval clears zero on
USPTO and LawBench and touches it on S2D ($p=\tmSdP$).

\subsection{Does the Evolutionary Search Matter?}
\label{sec:analysis-search}

Generation~0 (Table~\ref{tab:rag}) removes the search but also most of its
authoring calls. A budget-matched \emph{best-of-$N$} control keeps them:
$N{=}\bonN$ independent specifications from the same builder, with the
same item budget, fold partition, and selection statistic, but no failure
feedback, crossover, archive, or successive halving. It averages
\bonTriadAvg\% against \evoTriadAvg\% for the search at similar injected
context (\bonTriadCtx{} vs.\ \evoTriadCtx{} tokens). The paired gain of the
search is \bonPoolDelta~pp pooled (Table~\ref{tab:counterfactuals}), but
no task resolves it alone ($p=\bonSdP$, \bonUspP, and
\bonLawP). The control is single-seed, so we claim only that the search as
a whole improves on repeated sampling, and we attribute the gain to no
individual operator.

\subsection{Is the Memory Tied to Its Authoring Executor?}
\label{sec:analysis-portability}

Everything so far holds the executor fixed, so the authored content could
encode \gptoss{} idiosyncrasies. The frozen winners of
Table~\ref{tab:offline-multiseed} are
therefore served unmodified to a second frozen executor, \dsModel{}
(Table~\ref{tab:portability}).

\begin{table}[t]
\centering
\footnotesize
\setlength{\tabcolsep}{4pt}
\begin{tabular}{@{}lrclrr@{}}
\toprule
Task & No mem. & \sysname{} + DSV4 & $\Delta$ & $w/l$ \\
\midrule
S2D      & \dsMsNoMemSd  & \textbf{\dsMsHkgSdPm}  & +\dsMsDeltaSd  & \dsMsWlSd \\
USPTO    & \dsMsNoMemUsp & \textbf{\dsMsHkgUspPm} & +\dsMsDeltaUsp & \dsMsWlUsp \\
LawBench & \dsMsNoMemLaw & \textbf{\dsMsHkgLawPm} & +\dsMsDeltaLaw & \dsMsWlLaw \\
\midrule
Avg      & \dsMsNoMemAvg & \textbf{\dsMsHkgAvgPm} & +\dsMsDeltaAvg & \dsMsPoolWl \\
\bottomrule
\end{tabular}
\caption{\textbf{Portability to a second executor} (test accuracy, \%):
frozen \sysname{} winners served unmodified to \dsModel{} (DSV4) against
a paired no-memory arm. Mean $\pm$ sample s.d.\ over the three seeds;
$w/l$: pooled discordants over \dsMsN{} paired shots. All nine per-seed
exact McNemar tests reject equal discordance ($p\leq\dsMsPMax$).}
\label{tab:portability}
\end{table}

The transferred memory helps on every task and seed, with losses confined
to a handful of items on the two harder tasks, and LawBench set-level
micro-F1 rises from \dsMsNoMemLawF{} to \dsMsHkgLawFPm{}. Gains match the
memory-removal effect on the authoring executor
(\S\ref{sec:analysis-memory}) even though \dsModel{} starts from a
stronger no-memory floor. The search thus selects transferable task
knowledge, not a prompt tuned to one model's quirks, though searching
directly against \dsModel{} could do better still.

\subsection{Coverage and Generalization on LawBench}
\label{sec:analysis-coverage}

The LawBench split files are fixed (\S\ref{sec:setup}), so the seed only
permutes them and the coverage partition is the same in every run; we
pool the \lawCoverageSeedCount{} independently searched memories
over it. Exact accuracy falls
monotonically from fully observed charge sets (\lawSeenAcc) to new
combinations (\lawComboAcc) to a train-unseen charge (\lawUnseenAcc).
Even so, memory solves \lawStrictUnseenCorrect{}/\lawStrictUnseenN{}
pooled cases containing a charge that appears in neither the training
nor the validation file, and recovers
\lawUnseenRecallNum{}/\lawUnseenRecallDen{} (\lawUnseenRecallPct) of
atomic charge instances it never saw. The memory-free arm solves
\lawStrictUnseenNoMem{} such cases and recovers \lawUnseenRecallNoMem{}
unseen atomic charge instances: the answer contract and authored
definitions generalize beyond training.
\section{Limitations}
\label{sec:limitations}

The primary comparison rests on three authoring seeds on one lane
(Meta-Harness stays a single-seed anchor); intervals cluster on items, so
results generalize to new items, not new authoring runs, and the
USPTO/LawBench differences against MCE are unresolved. Operators are not
ablated individually: searching this artifact class beats building once,
though the population machinery need not be the budget's best use.
Text-memory control (\S\ref{sec:analysis-textcontrol}) uses a single
seed. Native-temperature-1 replay shifts the triad average from
\multiTriadAvg{} to \multiTriadAvgTOne{} (a robustness bound, not a
comparison); the study covers single-call prediction tasks with one primary
executor and a proprietary builder.
\section{Conclusion}
\label{sec:conclusion}

\sysname{} evolves external graph memory for a frozen language model: an LLM builder
writes typed specifications, a deterministic compiler creates hypergraphs,
and item-level Pareto search selects artifacts using validation predictions. When re-run against ACE,
 MCE, and Meta-Harness on the same executor and serving lane, \sysname{} achieves the best average
 across three task regimes, while paired removal tests attribute the gains to the selected memory. The graph is
 inspectable, the frozen artifact transfers unchanged across executors, and the search requires neither human
 feedback nor gradients. Moreover, the executor can author its own memory, demonstrating that evolved graph memory
is a practical improvement axis alongside weight updates.

\newpage
\section*{Ethical Statement}
This work uses only public benchmarks and involves no human subjects or personal
data. Although two tasks concern medical diagnosis and legal charge prediction,
our systems are research artifacts, not validated for clinical or legal use. Memory
authored from training data may inherit its biases; since every rule is an
inspectable graph node, it can be audited or removed.

\section*{Acknowledgments}
This work was partially supported by SYSTEC -- Systems and Technologies Center (UID/00147 $|$ DOI 10.54499/UID/00147/2025) and ARISE -- Associate Laboratory Advanced Production and Intelligent Systems (DOI 10.54499/LA/P/0112/2020), both funded by Funda\c{c}\~ao para a Ci\^encia e a Tecnologia (FCT), through the national funds;  and in part by the Project F2forALL, co-financed by European Union through the Programa Regional do Norte (NORTE 2030), within Portugal 2030, under Grant NORTE2030-FEDER-02700700.

\begin{small}
\bibliography{references}
\end{small}

\end{document}